%% file: main.tex
\documentclass[10pt,twocolumn,letterpaper]{article}
\usepackage{preprintlayout}

\input{preamble}
\usepackage{amsmath,amssymb,mathtools}
\usepackage{graphicx,booktabs,multirow,tabularx,array,colortbl}
\usepackage{nicematrix,tikz}
\usepackage{microtype,xspace}
\usepackage{placeins}\usepackage{dblfloatfix}
\usepackage{calc}
\usepackage{capt-of}
\definecolor{linkblue}{rgb}{0.21,0.49,0.74}
\usepackage[breaklinks,colorlinks,allcolors=linkblue]{hyperref}
\newcommand{\method}{\textnormal{\textsc{WarpGeo-VLA}}\xspace}

\newcommand{\na}{\ensuremath{\text{--}}}
\title{Warp Your View, Rethink Your Action:\\Geometry-Predictive VLA for Fine-Grained UAV Navigation}
\input{sec/authors}
\makeatletter
\patchcmd{\@maketitle}{\vskip .375in}{\vskip 0.236111in}{}{\PackageError{preprint}{Cannot set title top spacing}{}}
\patchcmd{\@maketitle}{\vspace*{24pt}}{\vspace*{10pt}}{}{\PackageError{preprint}{Cannot set author gap}{}}
\patchcmd{\@maketitle}{\vspace*{12pt}}{\vspace*{0pt}}{}{\PackageError{preprint}{Cannot set title bottom spacing}{}}
\makeatother
\begin{document}
\maketitle
\input{sec/abstract}
\begin{figure}[t]
  \centering
  \includegraphics[width=.965\columnwidth]{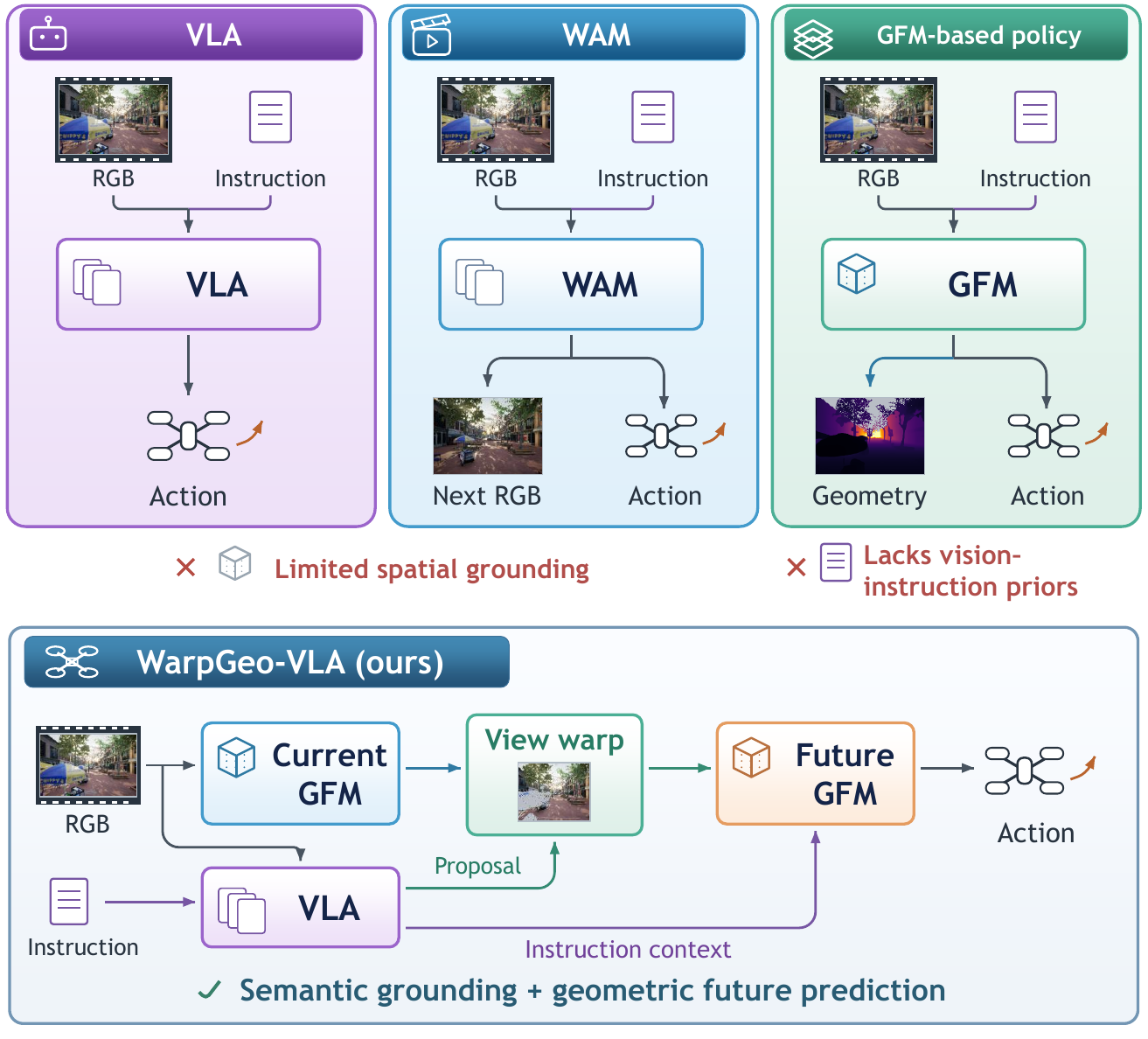}
  \caption{\textbf{Policy paradigms and their key challenges.} VLAs and WAMs lack explicit spatial grounding, while GFM-based policies lack pretrained vision--instruction alignment. \method combines VLA-based instruction conditioning with current geometry and pose-guided future-view prediction to refine UAV actions.}
  \label{fig:teaser_types}
\end{figure}
\input{sec/introduction}
\input{sec/related_work}
\input{sec/method}
\input{sec/experiments}
\input{sec/discussion}
\input{sec/conclusion}
\FloatBarrier
{\footnotesize\bibliographystyle{ieeenat_fullname}\bibliography{main}}
\clearpage
\onecolumn
\input{sec/submitted_supplement}
\end{document}

%% file: sec/authors.tex
\author{Le Liu\textsuperscript{1},
  Yuhang Yang\textsuperscript{1},
  Xuan Gao\textsuperscript{2},
  Zefan Tian\textsuperscript{2},
  Yiheng Zhang\textsuperscript{1}\\[2pt]
  Yuteng Ye\textsuperscript{2},
  Xueqiang Lv\textsuperscript{1},
  Di Xu\textsuperscript{2,*},
  Shizhou Zhang\textsuperscript{1,*}\\[6pt]
  \textsuperscript{1}Northwestern Polytechnical University\qquad
  \textsuperscript{2}Huawei Technologies Ltd.\qquad \textsuperscript{*}Corresponding authors}
\date{}

%% file: sec/abstract.tex
\begin{abstract}
Language-guided UAV navigation requires connecting instructions to three-dimensional motion and its visual consequences. Vision-language-action models (VLAs) and world action models (WAMs) often leave spatial structure implicit, while geometric foundation models (GFMs) encode spatial knowledge but lack vision--instruction priors for task-conditioned control. We present \method, which combines VLA instruction understanding with geometric prediction and action refinement. To support future prediction under large UAV viewpoint changes, we use current depth and a VLA motion proposal to warp the observed RGB image into a candidate future view. A shared geometric backbone estimates current depth and processes the warped view together with instruction-conditioned action tokens transferred from the VLA. The future stream jointly predicts depth and updates these tokens to generate a refined action chunk. Joint action and depth supervision connects instruction-conditioned control with future geometric reasoning. On UAV-Flow-Sim, \method achieves 83.88\% overall SR and 82.34\% mean SR, outperforming the previous state-of-the-art method WorldVLN by 5.86 and 8.96 percentage points, respectively. On IndoorUAV-VLA, it achieves 61.13\% SR and 21.28\% NDTW, improving over WorldVLN by 19.37 and 7.80 points, respectively. Ablations and qualitative analyses support the benefits of geometric prediction and action refinement, while training curves show faster convergence.
\end{abstract}

%% file: sec/introduction.tex
\section{Introduction}
\label{sec:introduction}

Language-guided UAV navigation is an important task in aerial embodied intelligence, connecting visual perception and instruction understanding with three-dimensional motion. Existing work spans long-horizon route following and goal-directed navigation~\citep{aerialvln,traveluav,citynav,lookasidevln}, and extends to instruction-conditioned flight skills~\citep{uavflow}, continuous indoor navigation~\citep{indooruav}, dialogue-guided control~\citep{aerialvla}, and autonomous flight in the wild~\citep{autofly}. We focus on fine-grained navigation, where UAVs must accurately approach or pass targets, shift position, and turn while controlling their position, heading, and spatial relationships to target objects. Navigation policies must therefore execute the instructed movements with spatial precision.

Predicting future scene geometry provides an explicit spatial basis for action refinement by linking a proposed movement to its expected spatial consequences. Current geometry describes the positions and distances of visible surfaces, while future geometry captures their expected arrangement after a translation or turn. Existing vision-language-action models (VLAs) learn instruction-conditioned action generation from visual-language representations~\citep{rt2,openvla,pi0}, while world action models (WAMs) further support decisions by predicting future images or latent features~\citep{worldvla,worldvln,worldfly}. However, depth and three-dimensional spatial relationships often remain implicit in these representations. Geometric foundation models (GFMs), pretrained on 3D reconstruction, provide explicit spatial information~\citep{dust3r,vggt,da3} and have been used in robotic manipulation policies~\citep{vga,gam}. These advances provide a foundation for improving UAV navigation through geometric prediction (Fig.~\ref{fig:teaser_types}), but using prediction to support fine-grained action generation presents two challenges.

The first challenge is to connect geometric prediction with the flight actions specified by an instruction. In the same scene, approaching a target, passing it on a specified side, and changing heading require different movements~\citep{uavflow,indooruav}. Scene geometry describes where surrounding objects are but does not, by itself, determine which action satisfies the instruction. Future geometric predictions must therefore be tied to the task and used to guide action refinement. This requires linking instructions, actions, and geometric prediction: the intended motion informs the prediction process, and the resulting geometric features inform final action generation.

The second challenge is to predict future geometry under the substantial viewpoint changes caused by UAV motion. Existing GFM-based policies jointly predict actions and future scene geometry represented as pointmaps or depth maps~\citep{gap,gam}. Large UAV translations and turns can substantially shift visible surfaces in the image, alter occlusions, and reveal previously unseen regions. Direct prediction must account for both scene structure and these motion-induced changes. For currently visible surfaces, projected positions in a candidate view can be computed from depth and candidate camera motion. Reprojection thus provides the predictor with an input that accounts for the proposed viewpoint change. Newly exposed regions remain unobserved, but the projected content offers a starting point for future geometric prediction.

To address these challenges, we present \method, which refines actions through future geometric prediction for fine-grained UAV navigation. A VLA uses the current observation and language instruction to produce a motion proposal and instruction-conditioned action tokens. Transferring these tokens to a geometric backbone brings the intended motion into geometric reasoning and allows geometric features to update the action representations. To account for the proposed viewpoint change, we use current depth and the motion proposal to reproject visible content from the current RGB image into a candidate future view. Current-depth estimation and future prediction share the same geometric backbone. The future stream processes the warped image and transferred tokens to jointly predict future depth and generate a refined action sequence. Joint action and depth supervision couples these processes: the proposal determines the viewpoint used for prediction, while predictive geometric features inform final action refinement.

Our contributions are threefold.
\begin{itemize}
\item We introduce a framework for geometric prediction and action refinement in fine-grained UAV navigation. It uses a VLA to generate motion proposals and connects future geometric prediction with instruction-conditioned action generation by transferring and updating action tokens that carry instruction context.
\item We develop a future geometric prediction mechanism supported by pose-conditioned RGB warping. Using current depth and a motion proposal, it projects visible scene content into a candidate future view, explicitly accounting for part of the image changes caused by camera motion before future prediction.
\item We achieve 83.88\% overall SR and 82.34\% mean SR on UAV-Flow-Sim, improving over WorldVLN by 5.86 and 8.96 points, respectively. On IndoorUAV-VLA, we achieve 61.13\% SR and 21.28\% NDTW, with gains of 19.37 and 7.80 points over WorldVLN. Ablations and qualitative analyses support geometric prediction and action refinement, while training curves show faster convergence.
\end{itemize}

%% file: sec/related_work.tex
\section{Related Work}
\label{sec:related}

\paragraph{Language-guided UAV navigation.}
Route-oriented navigation follows landmarks and observation history to reach instructed destinations or find specified targets over extended trajectories~\citep{aerialvln,traveluav,citynav,lookasidevln,skyvln,apex}. Fine-grained flight control instead focuses on instruction-specified translation, heading changes, and target-relative movement~\citep{uavflow,indooruav,worldvln,imagineuav,flightvla,uavtrackvla}, placing greater demands on spatial understanding~\citep{spatialsky}. Our work studies this fine-grained setting. Recent end-to-end policies connect language and visual observations directly to flight commands~\citep{uavflow,worldvln,worldfly,imagineuav,flightvla}, motivating the action-generation paradigms discussed next.

\paragraph{Vision-language-action and world action models.}
VLAs generate instruction-conditioned actions from pretrained visual-language representations~\citep{rt2,openvla,openvlaoft,pi0,pi05,gr00tn1}. WAMs couple action generation with prediction of future observations or latent states~\citep{worldvla,threedvla,videovla,motus}. Aerial predictive policies similarly use future latent transitions or generated views to decode flight actions~\citep{worldvln,worldfly,imagineuav}. These paradigms provide semantic and predictive priors, while depth and three-dimensional relationships often remain implicit~\citep{vga,gam}. Explicit spatial representations can help relate the instructed motion to its consequences in the scene.

\paragraph{Spatial representations and predictive geometry.}
Spatial policy learning enriches visual-language features through geometric alignment, depth supervision, and distillation~\citep{spatialforcing,gearvla,qdepthvla,focalvla}, or uses geometric models as policy backbones~\citep{vga,gam}. Such models draw on pretraining for reconstruction and matching~\citep{dust3r,mast3r,vggt,da3} or monocular depth estimation~\citep{depthanything,depthanythingv2}. Predictive geometry further supervises VLAs with future kinematics and scene structure~\citep{geopredict,geomvla}, or jointly predicts actions and geometric representations within a GFM~\citep{gap,gam}. We connect VLA action tokens to a shared geometric backbone for future-depth prediction and action refinement, using pose-conditioned RGB warping to account for UAV motion before prediction.

%% file: sec/method.tex
\section{Method}
\label{sec:method}

\subsection{Overview}
We consider language-conditioned UAV control from egocentric visual observations~\citep{uavflow,indooruav,worldvln}. At time $t$, the policy receives an RGB image $I_t$, an instruction $\ell$, and available state or observation-history context $s_t$. Following the action-chunk formulation~\citep{act,diffusionpolicy,openvlaoft,pi0}, it predicts $a_t=(a_{t,1},\ldots,a_{t,H})$, where $H$ is the prediction horizon. Each action $a_{t,k}=(\Delta x_k,\Delta y_k,\Delta z_k,\Delta\psi_k)\in\mathbb R^4$ specifies three translation components and a yaw change.

\begin{figure*}[t]
  \centering
  \includegraphics[width=.98\textwidth]{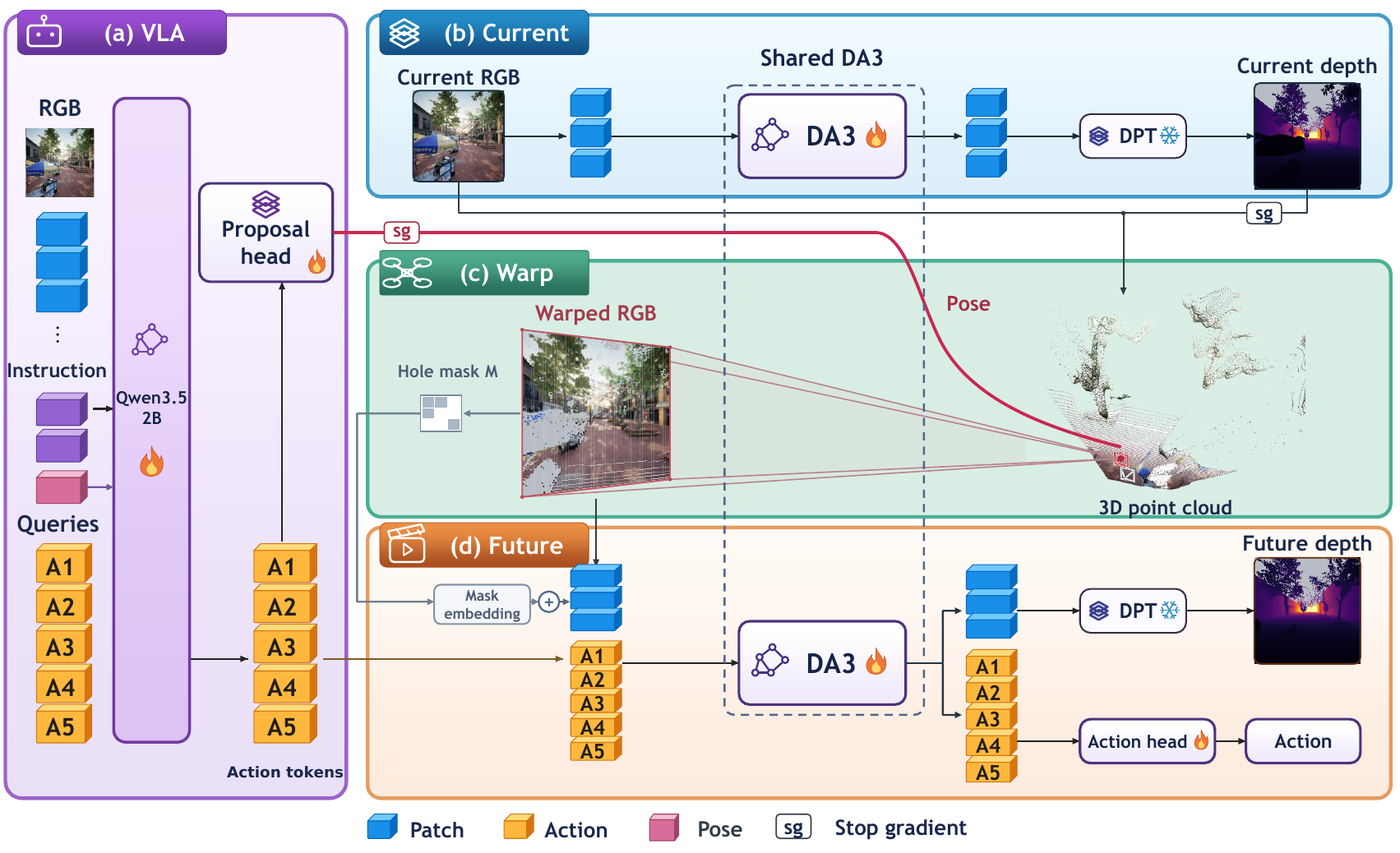}
  \caption{\textbf{Overview of \method.} (a) VLA motion proposals and action tokens. (b) Current-depth estimation. (c) Pose-conditioned RGB warping. (d) Future-depth prediction and action refinement. Current and future streams share DA3.}
  \label{fig:architecture}
\end{figure*}

\method has four components that use future geometric prediction to refine instruction-conditioned actions (Fig.~\ref{fig:architecture}). \textbf{(a) Instruction-conditioned action proposal} uses a multimodal large language model (MLLM) to produce action tokens and a candidate motion (Sec.~\ref{sec:action_proposal}). \textbf{(b) Current geometry estimation} predicts scene depth to locate the observed surfaces in 3D (Sec.~\ref{sec:current_geometry}). \textbf{(c) Action-conditioned view warping} projects the observed RGB image into the proposed viewpoint, accounting for camera motion before future prediction (Sec.~\ref{sec:view_warping}). \textbf{(d) Future geometry and action refinement} processes the warped view together with the transferred action tokens to predict future depth and refine the action chunk (Sec.~\ref{sec:future_refinement}). The current and future streams share one geometric backbone.

\subsection{Instruction-Conditioned Action Proposal}
\label{sec:action_proposal}
The geometric backbone needs instruction context to reason about the intended movement. We obtain this context from a pretrained MLLM, which connects the navigation instruction with the observed scene. UAV action supervision then adapts its visual-language representations to flight control. We append $H$ learned action-query tokens $Q_{\mathrm{act}}$ to give each action in the chunk an instruction-conditioned representation. The state $s_t\in\mathbb R^4$ records cumulative translation and yaw relative to the first observation, expressed in the initial UAV body frame. A pose encoder $E_{\mathrm{pose}}$ maps this state to an embedding inserted after the instruction tokens and before the action queries, providing accumulated motion context. The MLLM produces action-token features, which a proposal head decodes into a candidate action chunk,
\begin{align}
 H_t^{\mathrm{act}}&=f_{\theta}^{\mathrm{MLLM}}(I_t,\ell,E_{\mathrm{pose}}(s_t),Q_{\mathrm{act}}),\\
 a_t^p&=h_p(H_t^{\mathrm{act}}).
 \label{eq:proposal}
\end{align}
We supervise $a_t^p$ with demonstrated UAV actions and transfer $H_t^{\mathrm{act}}$ to the future stream. The proposal defines the movement used for warping, which also requires the current depth estimated next.

\subsection{Current Geometry Estimation}
\label{sec:current_geometry}
Projecting the current image into a proposed viewpoint requires the 3D positions of its visible surfaces. The current geometry stream uses a pretrained geometric backbone and a depth head to estimate $\hat D_t=f_c(I_t)$. For homogeneous pixel coordinate $\bar u=(u_x,u_y,1)^\top$ and camera intrinsics $K$, the corresponding 3D point is
\begin{equation}
 X_t(u)=\hat D_t(u)K^{-1}\bar u.
 \label{eq:backproject}
\end{equation}
Together with their RGB values, these points form the colored point cloud used for view warping in the next step.

\subsection{Action-Conditioned View Warping}
\label{sec:view_warping}
We use warping to estimate what the UAV would see after the proposed movement. Large translations and turns can substantially change the camera view. Current depth tells us where the visible surfaces are in 3D, and the proposal tells us how the camera would move. We use them to project the current RGB image into the proposed future viewpoint.

The proposed action chunk defines the camera transformation $T_{t+H\leftarrow t}(a_t^p)=(R_t,t_t)\in\mathrm{SE}(3)$ from the current view to the view at the end of the prediction horizon. The projected pixel location in the proposed viewpoint is
\begin{equation}
 u'(u)=\pi\!\left(K(R_tX_t(u)+t_t)\right),
 \label{eq:reproject}
\end{equation}
where $\pi([x,y,z]^\top)=(x/z,y/z)$ denotes perspective projection.

\paragraph{Pose-conditioned RGB warp.}
We construct the candidate future view using RGB reprojection with stopped gradients at the predicted depth and motion inputs. Here, $\operatorname{sg}$ denotes the stop-gradient operator. The warped observation is
\begin{equation}
 \tilde I_{t+H}=\mathcal W\!\left(I_t,\operatorname{sg}(\hat D_t),
 T_{t+H\leftarrow t}(\operatorname{sg}(a_t^p))\right).
 \label{eq:warp}
\end{equation}
We use a bilinear forward-splatting formulation, following work on forward image warping~\citep{softsplat}. Each projected source point contributes to its four neighboring target pixels with bilinear weights $w(v,u'(u))$. Visibility is determined using the minimum projected depth at each target pixel. We aggregate the retained RGB contributions as
\begin{equation}
 \tilde I_{t+H}(v)=
 \frac{\sum_u m_t(v,u)w(v,u'(u))I_t(u)}
 {\max\!\left(\sum_u m_t(v,u)w(v,u'(u)),\varepsilon\right)},
 \label{eq:splat}
\end{equation}
where $m_t(v,u)$ encodes source validity and visibility at target pixel $v$. Pixels receiving no valid contributions have zero RGB values.

\paragraph{Gradient routing.}
\label{sec:gradient_routing}
The warped image can differ from the actual future observation because of errors in the proposal, estimated depth, or camera motion. We want future supervision to improve the proposal and the warped view it produces. To support this, future-depth and refined-action losses backpropagate through the transferred action tokens to the MLLM. They update the VLA features used to generate the proposal, while expert actions supervise the proposal head.

We stop gradients at the current-depth and proposal inputs to warping (Eq.~\eqref{eq:warp}). This prevents future losses from directly changing depth and motion through RGB reprojection. The design is intended to stabilize joint training by reducing competition between these reprojection-driven updates and the supervision of current depth and proposed actions.

\subsection{Future Geometry and Action Refinement}
\label{sec:future_refinement}
Although gradient routing is designed to improve the proposal used for warping, the warped view may still contain pose errors and projection holes. We train a future pass through DA3 to handle these imperfect views while producing more accurate actions. It processes the warped image together with the VLA action tokens under future-depth and action supervision. The current and future passes share the same backbone.

\paragraph{Coverage-aware patch features.}
Reprojection leaves holes where visible source pixels provide no content. We identify these regions with a binary mask $M_{\mathrm{hole}}$, with value one at uncovered pixels and zero at covered pixels. A learned mask encoder produces one embedding per RGB patch. Adding this signal to the RGB features tells the backbone where projected evidence is missing and allows it to reason over the entire future view. We then concatenate the transferred action tokens,
\begin{equation}
 \begin{aligned}
 h_i&=E_{\mathrm{RGB}}(\tilde I_{t+H})_i
       +E_{\mathrm{mask}}(\operatorname{sg}(M_{\mathrm{hole}}))_i,\\
 Z_t&=\big[(h_i)_{i=1}^{N},H_t^{\mathrm{act}}\big],
 \end{aligned}
 \label{eq:future_input}
\end{equation}
where $N$ is the number of image patches. All patches remain available to attention.

\paragraph{Action refinement.}
As discussed above, the warped image can differ from the actual future observation. We train the future stream to update the action tokens using geometric features and expert-action supervision, so that the refined action can compensate for these view errors. Processing the input sequence with the shared backbone yields geometric patch features $F_{t+H}^{\mathrm{future}}$ and updated action tokens $\bar H_t^{\mathrm{act}}$. A depth head and an action head decode the respective representations,
\begin{equation}
 \hat D_{t+H}=h_D(F_{t+H}^{\mathrm{future}}),\qquad
 a_t=h_a(\bar H_t^{\mathrm{act}}).
 \label{eq:final}
\end{equation}
Future-depth supervision trains the backbone to predict the expert future scene from the warped input. The action head decodes the geometrically updated tokens into flight commands, adjusting the direction and magnitude of the proposed movement.

\subsection{Joint Training and Inference}
Both the proposed and refined action chunks are supervised by the expert action chunk $a_t^*$. The current and future depth predictions are supervised by $D_t^*$ and $D_{t+H}^*$, respectively, where the future target is the expert depth at horizon $H$. We use an L1 loss $\rho$ over the normalized four-dimensional action components. For both current and future predictions, the depth loss $\mathcal D$ is the equally weighted sum of L1, log-depth, and depth-gradient terms over valid pixels. The supervision terms are
\begin{align}
 \mathcal L_p&=\rho(a_t^p,a_t^*),&
 \mathcal L_f&=\rho(a_t,a_t^*),\\
 \mathcal L_c&=\mathcal D(\hat D_t,D_t^*;V_t),&
 \mathcal L_d&=\mathcal D(\hat D_{t+H},D_{t+H}^*;V_{t+H}),
 \label{eq:terms}
\end{align}
where $V_t$ and $V_{t+H}$ denote the valid depth pixels. We sum the four losses with equal weights
\begin{equation}
 \mathcal L=\mathcal L_p+\mathcal L_f+\mathcal L_c+\mathcal L_d.
 \label{eq:loss}
\end{equation}
We jointly optimize the MLLM, shared geometric backbone, pose encoder, and action heads, with the frozen depth heads providing a fixed geometric readout.

At inference, the policy estimates current depth, predicts a proposal, constructs the warped view, and decodes $H$ refined commands. The UAV executes the predicted actions, acquires a new RGB observation, and replans.

%% file: sec/experiments.tex
\section{Experiments}
\label{sec:experiments}

\subsection{Experimental Setup}
\paragraph{Datasets and metrics.}
To evaluate \method, we conduct experiments on two fine-grained UAV control benchmarks covering outdoor and indoor environments. UAV-Flow-Sim evaluates language-conditioned flight maneuvers~\citep{uavflow}, and IndoorUAV-VLA evaluates compositional instruction following in indoor scenes~\citep{indooruav}. We report success rate (SR) on both benchmarks and normalized dynamic time warping (NDTW)~\citep{ndtw} on IndoorUAV-VLA.

\paragraph{Baselines.}
Tables~\ref{tab:flow} and~\ref{tab:indoor} compare our policy with the navigation and VLA baselines reported in UAV-Flow and IndoorUAV~\citep{uavflow,indooruav}, together with WorldVLN~\citep{worldvln}. Baseline numbers are taken from these original papers.

\paragraph{Implementation details.}
We initialize the MLLM branch with Qwen3.5-2B~\citep{qwen35} and use a shared DA3-Giant backbone~\citep{da3} for current and future geometry. We use five-action chunks and warp with the cumulative five-step pose relative to the UAV's current body frame. We train for 15 epochs on UAV-Flow-Sim and 5 epochs on IndoorUAV-VLA, with an effective batch size of 24. The MLLM and geometric backbone are trained with LoRA adapters~\citep{lora}, while the DPT depth heads~\citep{dpt} remain frozen. Learning rates are $1\times10^{-5}$ for the MLLM adapters, $5\times10^{-5}$ for the DA3 adapters, and $5\times10^{-4}$ for the pose encoder and action heads.

\subsection{Main Results}
\begin{figure*}[!t]
\centering
\includegraphics[width=\textwidth]{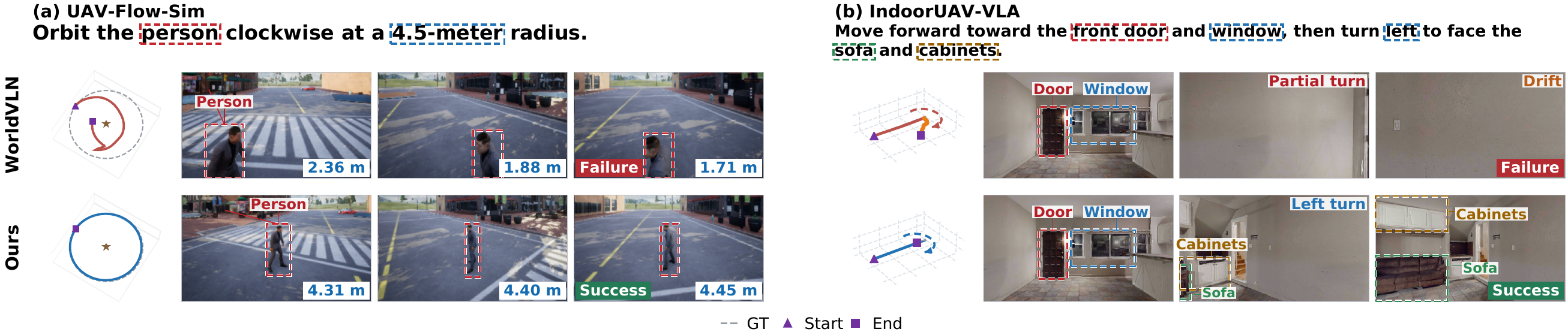}
\caption{\textbf{Trajectory comparison with WorldVLN.} Clockwise orbit around a person at a 4.5\,m radius (left) and indoor forward movement followed by a left turn (right). Each policy is shown with its trajectory and three observations. Dashed paths indicate GT. The star in the outdoor trajectory plots denotes the person.}
\label{fig:sota_trajectories}
\end{figure*}

\paragraph{Fine-grained outdoor flight.}
Table~\ref{tab:flow} shows that \method achieves 83.88\% overall SR and 82.34\% mean SR on UAV-Flow-Sim, improving over WorldVLN by 5.86 and 8.96 percentage points, respectively. Compared with WorldVLN, \method improves Surround and Pass SR by 58.33 and 35.00 points, respectively, while achieving 83.33\% on Land and 85.71\% on Approach. These results show substantial gains in maneuvers that require maintaining a spatial relationship with a target, together with strong landing and approach performance. They support using motion-conditioned geometric prediction to guide fine-grained flight control.

\begin{table*}[!t]
\centering
\caption{\textbf{Success Rates (SR, \%) on UAV-Flow-Sim.} Best results are bold and second-best results are underlined.}
\label{tab:flow}
\begingroup
\fontsize{8.5}{9.7}\selectfont
\setlength{\tabcolsep}{1.8pt}
\renewcommand{\arraystretch}{1.07}
\begin{NiceTabular*}{\textwidth}{@{\extracolsep{\fill}}lrrrrrrrrrrrr<{\hspace{5pt}}@{}}
\CodeBefore
\tikz \fill[black!5] ([xshift=5pt]1-|12) rectangle (9-|14);
\Body
\toprule
\textbf{Model} & \textbf{Approach} & \textbf{Retreat} & \textbf{Pass} & \textbf{Land} & \textbf{Turn} & \textbf{Move} & \textbf{Shift} & \textbf{Rotate} & \textbf{Surround} & \textbf{A/D} & \textbf{Overall} & \textbf{Mean} \\
\midrule
Seq2Seq-UAV & 0.00 & 0.00 & 2.50 & 0.00 & 0.00 & 0.00 & 0.00 & 0.00 & 0.00 & 0.00 & 0.37 & 0.25 \\
\addlinespace[1.6pt]
CMA-UAV & 0.00 & \underline{91.67} & 25.00 & 0.00 & 0.00 & 0.00 & 0.00 & 0.00 & 0.00 & 0.00 & 7.69 & 11.67 \\
\addlinespace[1.6pt]
Travel-UAV & 42.86 & \textbf{100.00} & 32.50 & 40.74 & 6.67 & 6.67 & 75.51 & 40.00 & \textbf{100.00} & 78.95 & 50.18 & 52.39 \\
\addlinespace[1.6pt]
OpenVLA-UAV & 47.62 & \textbf{100.00} & 55.00 & 40.74 & \underline{73.33} & 60.00 & \underline{85.71} & 6.67 & \textbf{100.00} & \underline{84.21} & 61.17 & 65.33 \\
\addlinespace[1.6pt]
$\pi_0$-UAV & 71.43 & \textbf{100.00} & \underline{62.50} & 72.22 & \textbf{80.00} & \underline{80.00} & 40.82 & \underline{60.00} & \underline{75.00} & 15.79 & 62.64 & 65.78 \\
\addlinespace[1.6pt]
WorldVLN & \textbf{95.24} & \underline{91.67} & 40.00 & \textbf{98.15} & 53.33 & \textbf{100.00} & \underline{85.71} & 33.33 & 41.67 & \textbf{94.74} & \underline{78.02} & \underline{73.38} \\
\midrule
\textbf{\method} & \underline{85.71} & \textbf{100.00} & \textbf{75.00} & \underline{83.33} & 60.00 & 53.33 & \textbf{97.96} & \textbf{73.33} & \textbf{100.00} & \textbf{94.74} & \textbf{83.88} & \textbf{82.34} \\
\bottomrule
\end{NiceTabular*}
\endgroup
\end{table*}

\paragraph{Compositional indoor navigation.}
On IndoorUAV-VLA, \method achieves 61.13\% SR and 21.28\% NDTW (Table~\ref{tab:indoor}), exceeding WorldVLN by 19.37 and 7.80 percentage points. The SR gains are largest on Easy and Medium tasks, where accurate local displacement and the composition of flight primitives are important. Higher NDTW across all three difficulty levels indicates closer agreement with reference trajectories. Together, these results show improvements in both reaching the instructed pose and following the intended course of motion.

\begin{table*}[!t]
\centering
\caption{\textbf{Results on IndoorUAV-VLA.} Success Rate (SR, \%) and NDTW (\%) on Easy, Medium, and Hard instruction splits and the full-test Average. Our SR uses the official Offline criterion, and NDTW follows official valid-case filtering. Best results are bold and second-best results are underlined.}
\label{tab:indoor}
\begingroup
\fontsize{8.5}{9.7}\selectfont
\setlength{\tabcolsep}{5.0pt}
\renewcommand{\arraystretch}{1.05}
\begin{NiceTabular*}{\textwidth}{@{\extracolsep{\fill}}lrrrrrrrr<{\hspace{5pt}}@{}}
\CodeBefore
\tikz \fill[black!5] ([xshift=12pt]1-|8) rectangle (12-|10);
\Body
\toprule
 & \multicolumn{2}{c}{\textbf{Easy}} & \multicolumn{2}{c}{\textbf{Medium}} & \multicolumn{2}{c}{\textbf{Hard}} & \multicolumn{2}{c}{\textbf{Average}} \\
\cmidrule(lr){2-3}\cmidrule(lr){4-5}\cmidrule(lr){6-7}\cmidrule(l){8-9}
\textbf{Model} & \textbf{SR/$\uparrow$} & \textbf{NDTW/$\uparrow$} & \textbf{SR/$\uparrow$} & \textbf{NDTW/$\uparrow$} & \textbf{SR/$\uparrow$} & \textbf{NDTW/$\uparrow$} & \textbf{SR/$\uparrow$} & \textbf{NDTW/$\uparrow$} \\
\midrule
GPT-4o   & 30.30 & 12.30 & 4.00 & 6.57 & 1.96 & 4.84 & 11.69 & 9.20 \\
Seq2Seq   & 1.60 & 2.63 & 1.20 & 2.74 & 1.03 & 3.03 & 1.33 & 2.74 \\
CMA       & 1.28 & 1.75 & 0.75 & 1.94 & 1.03 & 2.01 & 0.99 & 1.88 \\
OpenVLA   & 22.52 & 2.89 & 1.19 & 1.12 & 0.00 & 0.12 & 7.81 & 2.42 \\
$\pi_0$-FAST & 18.09 & 8.83 & 5.26 & 2.93 & 1.14 & 2.68 & 8.62 & 4.71 \\
NaVid     & 25.31 & 13.10 & 18.21 & 3.21 & 2.31 & 1.72 & 15.82 & 5.28 \\
$\pi_0$  & 46.58 & \underline{14.52} & 21.64 & 7.64 & 7.55 & 4.27 & 27.16 & 9.44 \\
WorldVLN & \underline{49.43} & 13.04 & \underline{37.72} & \underline{14.52} & \textbf{41.19} & \underline{12.80} & \underline{41.76} & \underline{13.48} \\
\midrule
\textbf{\method} & \textbf{77.90} & \textbf{26.97} & \textbf{57.08} & \textbf{21.05} & \underline{39.40} & \textbf{15.22} & \textbf{61.13} & \textbf{21.28} \\
\bottomrule
\end{NiceTabular*}
\endgroup
\end{table*}

\begin{figure*}[!t]
\centering
\includegraphics[width=\textwidth]{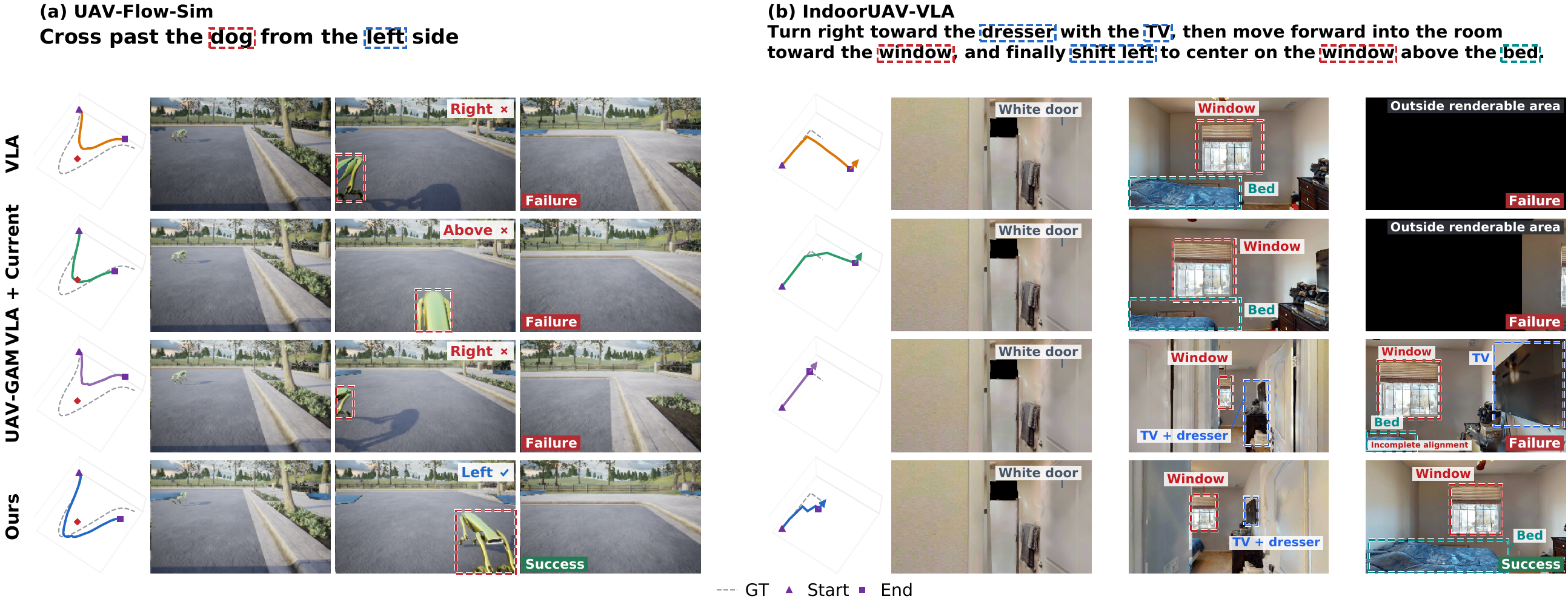}
\caption{\textbf{Trajectory comparison across policy configurations.} Left: passing the dog from its left side. Right: entering the room and aligning with the window above the bed. Rows show the four policies; columns show trajectories and three observations. Dashed paths indicate GT, and the red dot in the outdoor trajectory plots denotes the dog. Black indoor regions are outside the renderable scene.}
\label{fig:ablation_trajectories}
\end{figure*}

\begin{figure*}[!t]
\centering
\includegraphics[width=\textwidth]{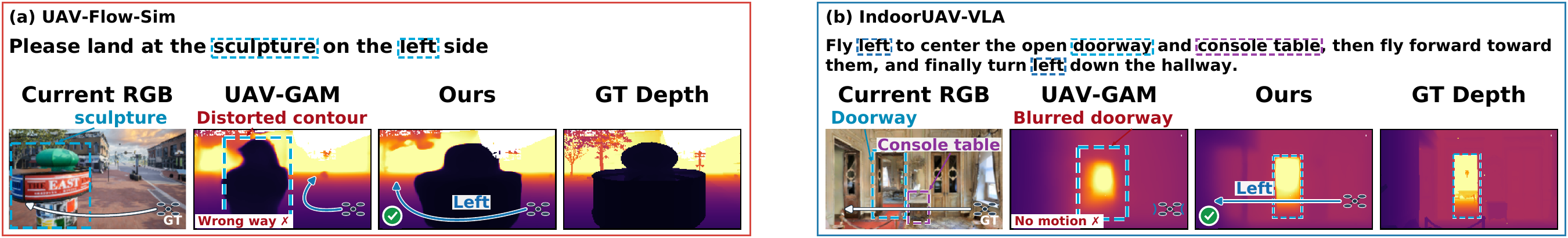}
\caption{\textbf{Future-depth prediction on both benchmarks.} Sculpture landing (left) and indoor doorway navigation (right). Columns show current RGB, UAV-GAM future depth, our warp-based future depth, GT depth. GT arrows on current RGB indicate expert motion. Dashed boxes highlight compared regions.}
\label{fig:warp_depth}
\end{figure*}

\subsection{Ablation Study}
We compare the full policy with two component ablations and a geometric-policy baseline (Table~\ref{tab:ablation}). \textbf{w/o geometry} is VLA-only, where Qwen3.5-2B directly predicts actions. \textbf{w/o warp-based future prediction} is VLA + Current, which transfers the VLA action tokens to the current-view GFM to predict actions and current depth. \textbf{UAV-GAM (adapted)} adapts GAM~\citep{gam} to UAV control, predicting future geometry and actions with a geometric backbone and learned predictor. The full policy adds proposal-conditioned warping and future geometric reasoning to refine the VLA action tokens.

On UAV-Flow-Sim, the full policy reaches 83.88\% overall SR, exceeding VLA-only by 4.39 points and VLA + Current by 4.76 points. VLA + Current reaches 79.12\%, compared with 79.49\% for VLA-only, indicating that current-view geometry alone provides limited gains on this benchmark.

On IndoorUAV-VLA, current geometry improves SR from 58.38\% to 60.72\%, and future prediction further increases it to 61.13\%. NDTW follows the same progression from 20.58 to 21.00 and 21.28, indicating closer agreement with the reference trajectories as current and future geometry are introduced. The full policy improves over current-only refinement on both benchmarks, supporting the use of motion-conditioned future geometry for action prediction. UAV-GAM obtains 67.40\% on UAV-Flow-Sim and 55.66\% on IndoorUAV-VLA, below all VLA-based configurations. The full policy exceeds it by 16.48 and 5.47 points, respectively. This gap suggests that learning instruction--action alignment directly through a geometric backbone can be difficult with the available UAV demonstrations. VLA initialization supplies task-conditioned action representations for subsequent geometric reasoning.

\begin{table}[t]
\centering
\caption{\textbf{Ablation study.} Overall SR (\%) on both benchmarks and NDTW (\%) on IndoorUAV-VLA. Best results are bold and second-best results are underlined.}
\label{tab:ablation}
\begingroup
\footnotesize
\setlength{\tabcolsep}{3pt}
\renewcommand{\arraystretch}{1.12}
\begin{tabular*}{\columnwidth}{@{\extracolsep{\fill}}lrrr@{}}
\toprule
 & \textbf{UAV-Flow-Sim} & \multicolumn{2}{c}{\textbf{IndoorUAV-VLA}} \\
\cmidrule(lr){2-2}\cmidrule(l){3-4}
\textbf{Configuration} & \textbf{SR$\uparrow$} & \textbf{SR$\uparrow$} & \textbf{NDTW$\uparrow$} \\
\midrule
UAV-GAM (adapted) & 67.40 & 55.66 & 19.63 \\
w/o geometry & \underline{79.49} & 58.38 & 20.58 \\
w/o warp-based future & 79.12 & \underline{60.72} & \underline{21.00} \\
\textbf{\method\ (full)} & \textbf{83.88} & \textbf{61.13} & \textbf{21.28} \\
\bottomrule
\end{tabular*}
\endgroup
\end{table}

\begin{figure}[!t]
\centering
\includegraphics[width=\columnwidth]{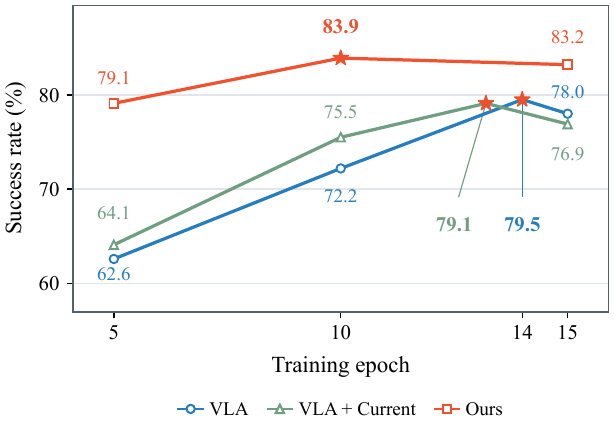}
\caption{\textbf{Training convergence on UAV-Flow-Sim.} Overall SR (\%) during training with five-step execution. Stars mark the highest observed SR for each policy.}
\label{fig:convergence}
\end{figure}

\subsection{Results Analysis}
\subsubsection{Trajectory Analysis}
We examine trajectories and observations under matched instructions and initial states for comparison with external baselines (Fig.~\ref{fig:sota_trajectories}) and the ablation configurations (Fig.~\ref{fig:ablation_trajectories}).

Figure~\ref{fig:sota_trajectories} compares \method with WorldVLN. In the outdoor orbit task, WorldVLN moves progressively closer to the person, departing from the instructed 4.5\,m radius. Our policy maintains the requested distance more closely. In the indoor example, WorldVLN partially turns and then translates toward the wall, while our policy completes the left turn to face the sofa and cabinets. This behavior suggests that a video-predictive policy can confuse a required viewpoint rotation with translational movement. Explicit pose-conditioned warping may help distinguish their different effects on the observed scene.

Figure~\ref{fig:ablation_trajectories} compares instruction execution across the policy configurations. On UAV-Flow-Sim, VLA-only and UAV-GAM pass the dog from the right, while VLA + Current passes above it. With future geometric prediction, the full policy makes a larger lateral adjustment and passes from the instructed left side. This behavior is consistent with using the predicted spatial outcome to refine the direction and magnitude of the maneuver. On IndoorUAV-VLA, the instruction requires turning toward the TV and dresser, entering the room, and shifting left to align with the window above the bed. VLA-only and VLA + Current end outside the renderable region. UAV-GAM enters the room but leaves the lateral alignment incomplete, while \method completes the sequence.

\subsubsection{Depth Prediction Analysis}

Figure~\ref{fig:warp_depth} relates future-depth prediction to the intended movement. The GT arrows overlaid on current RGB show the expert motion, while arrows beside the predictions illustrate the corresponding model motion. In the outdoor example, the curved GT arrow indicates landing from the sculpture's left side. UAV-GAM distorts the sculpture contour and underestimates the motion magnitude. Our warp-based prediction more closely matches GT depth and the illustrated leftward motion. In the indoor example, the straight GT arrow indicates moving left to center the doorway. UAV-GAM shows little motion and a blurred doorway, while our prediction captures the leftward view change and preserves its structure. These examples suggest that our warping module improves future-geometry prediction, thereby providing better geometric guidance for more accurate action prediction.

\begin{table}[t]
\centering
\caption{\textbf{Effect of execution horizon.} SR and NDTW (\%) for one-step and five-step execution. IndoorUAV-VLA uses 795 tasks completed by both partial evaluation runs. $N$ is the task count.}
\label{tab:execution_horizon}
\begingroup
\fontsize{8.5}{9.7}\selectfont
\setlength{\tabcolsep}{2pt}
\renewcommand{\arraystretch}{1.10}
\begin{tabular*}{\columnwidth}{@{\extracolsep{\fill}}lrrrrr@{}}
\toprule
\textbf{Benchmark} & $N$ & \multicolumn{2}{c}{\textbf{1-step}} & \multicolumn{2}{c}{\textbf{5-step}} \\
\cmidrule(lr){3-4}\cmidrule(l){5-6}
 & & \textbf{SR$\uparrow$} & \textbf{NDTW$\uparrow$} & \textbf{SR$\uparrow$} & \textbf{NDTW$\uparrow$} \\
\midrule
UAV-Flow-Sim & 273 & \underline{77.29} & \na & \textbf{83.88} & \na \\
IndoorUAV-VLA & 795 & \underline{15.85} & \underline{13.68} & \textbf{57.48} & \textbf{21.57} \\
\bottomrule
\end{tabular*}
\endgroup
\end{table}

\subsubsection{Training Convergence}

Figure~\ref{fig:convergence} compares the three policies during training. At epoch 5, \method reaches 79.1\% overall SR, compared with 62.6\% for VLA-only and 64.1\% for VLA + Current. By epoch 10, its SR reaches 83.9\%, exceeding both baselines throughout the plotted training period. These results show that the full policy learns successful flight behavior earlier and reaches higher success rates.

\enlargethispage{12pt}
\subsubsection{Execution Horizon}
\label{sec:execution_horizon}
Table~\ref{tab:execution_horizon} compares one-step and five-step execution. The indoor comparison uses the 795 tasks completed by both partial evaluation runs within the 9,358-task test set.

\newpage
Five-step execution raises SR from 77.29\% to 83.88\% on UAV-Flow-Sim and from 15.85\% to 57.48\% on the indoor subset. Indoor NDTW also increases from 13.68\% to 21.57\%. This may reflect alignment with the five-action prediction horizon. Warping uses the proposed end-of-chunk pose, so completing the motion segment may better align execution with the future geometry used for action refinement.

\subsubsection{Computational Profile}
We profile our policy on one GPU and WorldVLN on three GPUs of the same model. The peak inference memory is 10.15\,GiB for our policy and 41.39\,GiB summed across the three GPUs for WorldVLN. The request latency is 158.94\,ms for our policy and 55.95\,s for WorldVLN. Dividing each request latency by its number of output actions gives an amortized latency of 31.79\,ms and 3,496.88\,ms per action, respectively. These measurements show lower memory use and amortized latency for our policy under the tested configurations.

%% file: sec/discussion.tex
\section{Discussion and Limitations}
\label{sec:discussion}
Our framework adds two geometric-backbone passes to a VLA policy for current-depth estimation and future geometric prediction, increasing inference cost relative to a single-pass VLA. Future work could explore lighter geometric backbones and feature reuse to improve efficiency. Performance on the Hard split of IndoorUAV-VLA also leaves room for improvement. One possible factor is limited long-term observation context, which may make it harder to track progress and recover from errors across multiple maneuvers. Incorporating longer observation histories, persistent memory, and explicit task-progress modeling could further support compositional UAV navigation.

%% file: sec/conclusion.tex
\section{Conclusion}
We presented \method, a geometry-predictive policy for fine-grained language-guided UAV navigation. The framework combines VLA-based instruction--action alignment with the spatial representations of a geometric foundation model. Action-conditioned RGB warping constructs a candidate future view, and VLA action-token transfer supplies the corresponding task context. Joint future-depth and action prediction then updates the flight command using predictive geometric features. This design connects semantic, geometric, and predictive priors within a jointly trained navigation policy. Evaluations on UAV-Flow-Sim and IndoorUAV-VLA and controlled ablations demonstrate the effectiveness of geometric future prediction and action refinement for fine-grained UAV navigation. These findings support using predicted future geometry to guide instruction-conditioned UAV actions.

%% file: sec/submitted_supplement.tex
\newcommand{\supppage}[2]{\thispagestyle{empty}\AddToHookNext{shipout/foreground}{\put(0,-\paperheight){\includegraphics[page=#1]{supplementary.pdf}}#2}\null\clearpage}
\pdfbookmark[1]{Supplementary Material}{submitted-supplement}
\supppage{1}{\put(359.598bp,-468.185bp){\hypertarget{sup.table.1}{}}\put(366.238bp,-353.889bp){\hyperlink{sup.cite.uavflow}{\phantom{\rule{6.974bp}{8.926bp}}}}\put(330.290bp,-439.593bp){\hyperlink{sup.table.1}{\phantom{\rule{12.302bp}{10.944bp}}}}\put(503.411bp,-652.220bp){\hyperlink{sup.cite.indooruav}{\phantom{\rule{6.973bp}{8.787bp}}}}}
\supppage{2}{\put(94.114bp,-314.106bp){\hypertarget{sup.table.2}{}}\put(97.750bp,-612.926bp){\hypertarget{sup.table.3}{}}\put(152.731bp,-210.481bp){\hyperlink{sup.cite.gam}{\phantom{\rule{6.974bp}{8.787bp}}}}\put(213.747bp,-296.324bp){\hyperlink{sup.table.2}{\phantom{\rule{12.302bp}{10.944bp}}}}\put(452.662bp,-106.869bp){\hyperlink{sup.cite.indooruav}{\phantom{\rule{6.974bp}{8.787bp}}}}\put(540.976bp,-264.443bp){\hyperlink{sup.table.2}{\phantom{\rule{12.723bp}{10.944bp}}}}\put(82.027bp,-551.308bp){\hyperlink{sup.table.3}{\phantom{\rule{12.723bp}{10.944bp}}}}}
\supppage{3}{\put(357.591bp,-579.396bp){\hypertarget{sup.figure.1}{}}\put(98.274bp,-358.625bp){\hypertarget{sup.table.4}{}}\put(175.723bp,-118.964bp){\hyperlink{sup.cite.uavflow}{\phantom{\rule{6.974bp}{8.927bp}}}}\put(239.241bp,-322.062bp){\hyperlink{sup.cite.sam3}{\phantom{\rule{6.974bp}{8.787bp}}}}\put(434.940bp,-83.098bp){\hyperlink{sup.cite.da3}{\phantom{\rule{6.974bp}{8.926bp}}}}\put(103.591bp,-448.727bp){\hyperlink{sup.cite.gam}{\phantom{\rule{6.475bp}{8.107bp}}}}\put(81.342bp,-519.266bp){\hyperlink{sup.table.4}{\phantom{\rule{12.397bp}{8.927bp}}}}\put(98.853bp,-640.035bp){\hyperlink{sup.figure.1}{\phantom{\rule{12.723bp}{10.944bp}}}}\put(373.462bp,-649.972bp){\hyperlink{sup.table.4}{\phantom{\rule{12.723bp}{8.926bp}}}}}
\supppage{4}{\put(360.797bp,-287.196bp){\hypertarget{sup.figure.2}{}}\put(98.939bp,-679.603bp){\hypertarget{sup.figure.3}{}}\put(242.809bp,-230.570bp){\hyperlink{sup.figure.2}{\phantom{\rule{12.408bp}{10.943bp}}}}\put(72.633bp,-290.346bp){\hyperlink{sup.figure.2}{\phantom{\rule{12.439bp}{10.944bp}}}}\put(346.114bp,-102.052bp){\hyperlink{sup.figure.3}{\phantom{\rule{12.724bp}{10.944bp}}}}}
\supppage{5}{\put(144.966bp,-691.038bp){\hypertarget{sup.figure.4}{}}\put(86.007bp,-119.591bp){\hyperlink{sup.figure.4}{\phantom{\rule{12.513bp}{10.943bp}}}}}
\supppage{6}{\put(263.271bp,-620.715bp){\hypertarget{sup.figure.5}{}}\put(89.882bp,-99.531bp){\hyperlink{sup.figure.5}{\phantom{\rule{12.513bp}{10.944bp}}}}\put(105.384bp,-99.531bp){\hyperlink{sup.figure.7}{\phantom{\rule{12.513bp}{10.944bp}}}}}
\supppage{7}{}
\supppage{8}{\put(58.500bp,-624.743bp){\hypertarget{sup.cite.da3}{}}\put(58.500bp,-568.952bp){\hypertarget{sup.cite.gam}{}}\put(317.955bp,-539.796bp){\hypertarget{sup.cite.indooruav}{}}\put(58.500bp,-535.079bp){\hypertarget{sup.cite.sam3}{}}\put(317.955bp,-595.323bp){\hypertarget{sup.cite.uavflow}{}}\put(262.276bp,-493.236bp){\hypertarget{sup.figure.7}{}}}